\documentclass[letterpaper,10pt,journal,twoside]{IEEEtran}
\usepackage{algorithm}
\usepackage{algpseudocode}
\usepackage{cite}
\usepackage{amsmath,amssymb,amsfonts,bm}
\usepackage{graphicx}
\usepackage{booktabs,multirow}
\usepackage[table]{xcolor}
\usepackage{tikz}
\usetikzlibrary{arrows.meta,positioning,fit}
\usepackage{url}
\usepackage[hidelinks]{hyperref}
\graphicspath{{figures/}}
\usepackage{stfloats}
\usepackage{academicons}
\usepackage{xcolor}
\definecolor{orcidlogocol}{HTML}{A6CE39}

\usepackage{scalerel}
\usetikzlibrary{svg.path}

\tikzset{
  orcidlogo/.pic={
    \fill[orcidlogocol] svg{M256,128c0,70.7-57.3,128-128,128C57.3,256,0,198.7,0,128C0,57.3,57.3,0,128,0C198.7,0,256,57.3,256,128z};
    \fill[white] svg{M86.3,186.2H70.9V79.1h15.4v48.4V186.2z}
                 svg{M108.9,79.1h41.6c39.6,0,57,28.3,57,53.6c0,27.5-21.5,53.6-56.8,53.6h-41.8V79.1z M124.3,172.4h24.5c34.9,0,42.9-26.5,42.9-39.7c0-21.5-13.7-39.7-43.7-39.7h-23.7V172.4z}
                 svg{M88.7,56.8c0,5.5-4.5,10.1-10.1,10.1c-5.6,0-10.1-4.6-10.1-10.1c0-5.6,4.5-10.1,10.1-10.1C84.2,46.7,88.7,51.3,88.7,56.8z};
  }
}

\newcommand\orcidicon[1]{\href{https://orcid.org/#1}{\mbox{\scalerel*{
\begin{tikzpicture}[yscale=-1,transform shape]
\pic{orcidlogo};
\end{tikzpicture}
}{|}}}}
\begin{document}

\title{AERIS-SLAM: Active-Emitter Robust Infrared\\ Structural SLAM for Extreme Low-Light Scenes}

% \author{\IEEEauthorblockN{Anonymous Authors}}

\author{Nathan Shankar$^{\orcidicon{0000-0002-7255-2985}}$,  Hujun Yin$^{\orcidicon{0000-0002-9198-5401}}$, and Pawel Ladosz$^{\orcidicon{0000-0002-1154-8333}}$%
\thanks{This work was supported by Robotics and Artificial Intelligence Collaboration (RAICo).
(Corresponding author: Nathan Shankar.)
The authors are with the the Mechanical, Aerospace and Civil Engineering and the Electrical and Electronics Departments at the University of Manchester, Manchester, United Kingdom, M13 9PL. (e-mail: nathan.shankar@manchester.ac.uk).
}}

\maketitle

\begin{abstract}
Active infrared (IR) stereo cameras provide intensity and depth even when lights are absent, making them an alternative for robots in low-light and unlit environments. Their projector, however, also projects a dense dot pattern onto every IR frame. Because a dot's image position follows the depth of the surface it lands on rather than camera motion, a feature tracker that locks onto the pattern can report almost no movement while the camera travels several metres. We present AERIS-SLAM, a sparse IR--depth SLAM system that removes projector responses with morphological opening and tracks scene boundaries instead. On six Vicon-referenced indoor recordings, unmodified ORB-SLAM3 stays initialised on raw IR yet fails to detect any motion over 7.9--26.4\,m paths, while AERIS-SLAM tracks every frame with minimal absolute trajectory error. Component tests show that suppressing the pattern alone is not enough, and that the correlated residual and directional weighting are what make tracking reliable.
\end{abstract}


\section{Introduction}
Robots that inspect tunnels, plant rooms or decommissioning sites often work in low-light scenes. A visible-light camera has little to offer here and enhancement networks can brighten a dark image but cannot restore texture the sensor never captured~\cite{guo2020zerodce,yan2025hvi,shankar2026clearir}. An onboard light source can be impractical and brings its own problems, such as shadows, which the approach here avoids. Active stereo cameras such as the Intel RealSense D455 sidestep this by carrying their own IR illumination, a near-infrared projector casts a pseudo-random dot pattern that gives the stereo matcher texture, so the camera returns IR intensity and metric depth even in complete darkness~\cite{keselman2017intel}, with less sensitivity to shadows. Since robots already carry these sensors, this information is worth exploiting for visual SLAM rather than discarding it or using it only for depth.

\begin{figure}[!h]
    \centering
    \includegraphics[width=0.45\linewidth]{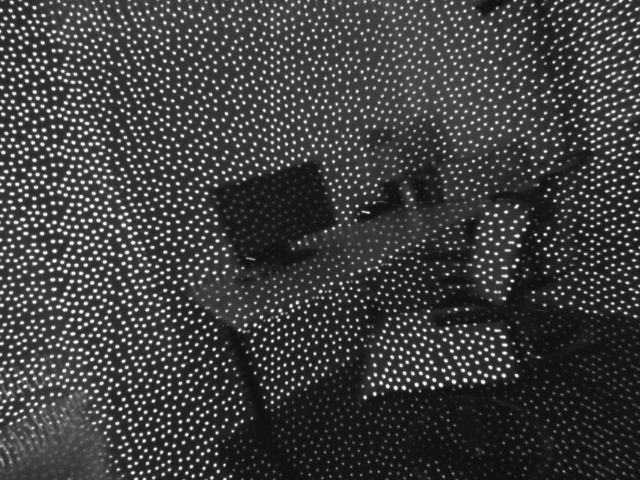}
    \caption{Indoor office area in a low-light Realsense infrared image}
    \label{fig:office}
\end{figure}

\begin{figure}[!h]
    \centering
    \includegraphics[width=0.9\linewidth]{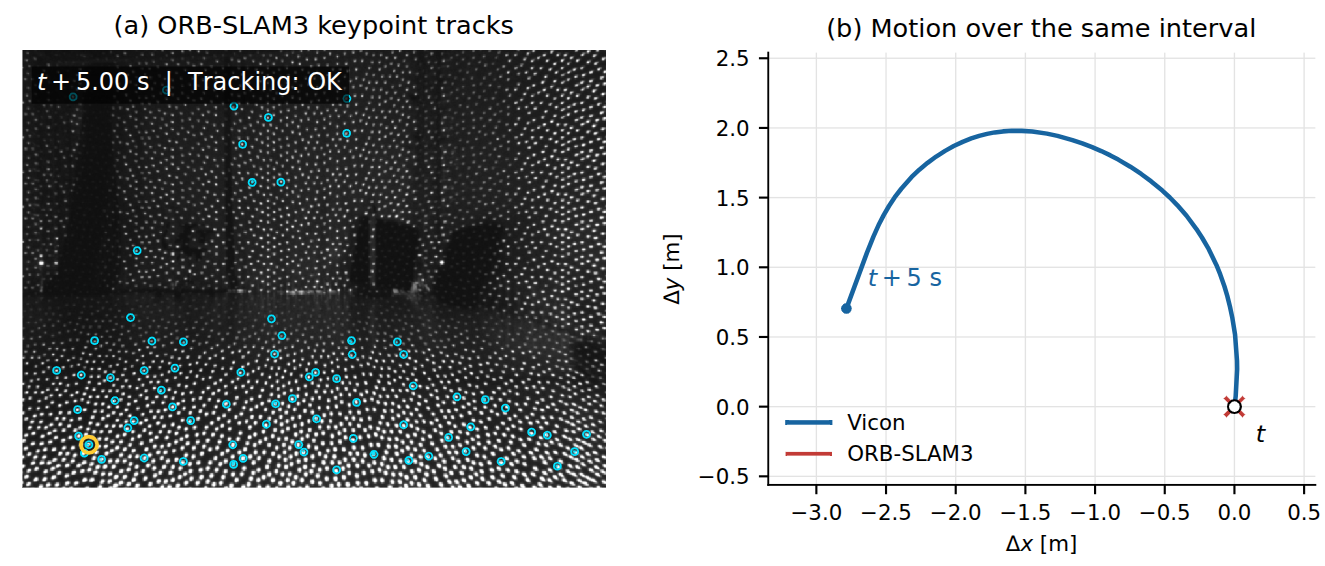}
    \vspace{-1.3em}
    \caption{Features tracked lie on emitter dots showing no motion}
    \label{fig:tracks}
\end{figure}

The challenge is that the projector pattern appears in every IR image a visual SLAM system would track, as shown in Fig.~\ref{fig:office}. When the camera translates laterally alongside a planar wall at roughly constant distance and orientation, the projected dots stay nearly stationary in image coordinates even though they illuminate different physical points. Corner detectors respond strongly to them, descriptors match them reliably across frames, and the estimator concludes the camera is barely moving. We observe exactly this with ORB-SLAM3~\cite{campos2021orb} in Fig.~\ref{fig:tracks} even though it initialises on every recording, and never reports tracking loss, it only estimates a few centimetres of motion, since most tracked features lie on near-static emitter dots, with the rest on the ground, a surface that would otherwise offer no good features to track.

There are several ways around the pattern. The projector can be switched off on alternate frames~\cite{nvidia2026interleaving}, but in true darkness the emitter-off frames carry little signal. Alternatively, a learned network can reconstruct the IR image before tracking~\cite{shankar2026clearir}, at the cost of running a learned model, or direct methods can align near-IR and depth images under active lighting~\cite{kong2021direct}. This work instead keeps sparse, hand-designed features while suppressing compact bright responses, tracking the remaining scene boundaries, and weighting each boundary feature's image and depth measurements consistently in the estimator.

This work makes four contributions:
\begin{itemize}
\item an IR front end that removes compact projector texture with morphological opening and detects, describes, and refines structural boundary features on the opened image.
\item an IR-depth observation model in which the image coordinate and the synthetic right-image coordinate share one measurement and are weighted jointly, with directional image information taken from the local gradient structure.
\item an evaluation that exposes the near-stationary failure of conventional IR-depth tracking and measures correspondence consistency, trajectory accuracy and the contribution of each component.
\item The first sparse feature based SLAM pipeline that recovers metric motion directly from emitter-on active-IR images in near-total darkness, without a learned front end.
\end{itemize}

\section{Related Work}
\label{sec:related_work}

\subsection{Feature-based SLAM}
ORB-SLAM3~\cite{campos2021orb} is the standard reference for sparse visual SLAM, and systems such as S-PTAM~\cite{pire2017s}, ProSLAM~\cite{schlegel2018proslam} and OpenVSLAM~\cite{sumikura2019openvslam} differ mainly in their back ends. Most of them assume that detected image features belong to static points in the world, and their corner and blob based detectors respond strongly to compact bright spots which look like features. Despite their optimised backend, these methods fail as they have similar frontends and the projector patterns create ghost features that these SLAM algorithms track and map.

Direct methods such as LSD-SLAM~\cite{engel2014lsd} and BAD SLAM~\cite{schops2019bad} estimate camera motion by aligning image appearance rather than matching feature descriptors. Their photometric residuals rely on a scene point having approximately consistent brightness across views. A camera-mounted projector can break this assumption: as the camera moves, different parts of the scene receive the projected light. ~\cite{kong2021direct} addresses active illumination with a direct near-IR--depth SLAM system, making their work closely related to ours. We instead retain sparse feature tracking and explicitly suppress the projector pattern before detection. The RealSense projector supplies strong image contrast in darkness, but its compact dots create artificial texture that do not follow scene motion. By removing these responses, our front end detects and describes the structural boundaries that remain.

\subsection{Dense RGB-D SLAM}
Dense systems sidestep the image problem by tracking against a model built from depth. KinectFusion~\cite{newcombe2011kinectfusion} registers each depth frame to a truncated signed distance field with point-to-plane iterative closest point (ICP), and ElasticFusion~\cite{whelan2016elasticfusion} combines a geometric ICP term with a photometric term on the RGB image over a surface element map. Both rely on heavy computing, and the photometric term of the latter needs an RGB stream that carries little signal in our dark recordings. Our depth-only ICP baseline (Sec.~\ref{sec:failure}) shows that geometry alone follows the motion but drifts by 0.53--1.41\,m on these trajectories. AERIS-SLAM keeps depth for metric scale but takes its constraints from the IR image, runs on a CPU, and closes loops through a descriptor vocabulary.

\subsection{Edge and line features}
Edge SLAM~\cite{maity2017edgeslam} detects Canny~\cite{canny1986computational} edge points and tracks them with optical flow, and PL-SLAM~\cite{pumarola2017plslam} adds LSD~\cite{vongioi2010lsd} line segments to ORB points. These methods target scenes with too little texture. A raw active-IR image has the opposite problem as the projector dots create strong gradients in every orientation, so a boundary detector run directly on the stream also locks onto them, as our own detector does on raw IR (Table~\ref{tab:ablation}). Grey-scale morphological opening~\cite{soille2003morphological} removes bright structures smaller than a chosen structuring element while preserving broader intensity variation, which makes it a natural way to separate the dots from the scene structure behind them.

\subsection{Localisation without visible light}
Thermal cameras measure emitted rather than reflected radiation and have been used for direct thermal--inertial odometry~\cite{khattak2019thermal} and depth-aided thermal SLAM~\cite{shin2019thermal}. Dark-SLAM~\cite{chen2024dark} and Twilight SLAM~\cite{singh2023twilight} pair low-light enhancement of the RGB stream with visual SLAM. We do not include them as baselines because they need an RGB input and in our dark recordings its mean intensity is below five grey levels, and every RGB enhancement method in Table~\ref{tab:published} fails to initialise despite using SOTA enhancement techniques to improve the image quality. For RealSense D4xx cameras, Nvidia recommends emitter interleaving to send emitter off IR frames to visual SLAM and emitter on frames to depth estimation~\cite{nvidia2026interleaving}, however our work proposes a way to do vSLAM without having to turn the emitter on and off which could help provide stable IR images and also stable depth.

\subsection{Enhancement and IR reconstruction}
Other approaches for navigation in low light scenes improves the image before tracking, with classical methods such as CLAHE~\cite{zuiderveld1994clahe} and Retinex models~\cite{cai2017retinex} or learned ones such as Zero-DCE~\cite{guo2020zerodce}, LLFormer~\cite{wang2023llformer} and CIDNet~\cite{yan2025hvi}. Learned detectors and matchers~\cite{detone2018superpoint,sarlin2020superglue,lindenberger2023lightglue} are now common front ends for such pipelines. In CLEAR-IR~\cite{shankar2026clearir}, which removes the projector pattern with a dual-stream network and synthesises high-contrast images for feature tracking in total darkness. Learned restoration of this kind needs GPU hardware. AERIS-SLAM instead of synthesising a cleaner image, it changes what counts as a feature, extracting physical boundaries without learning so that the whole front end runs on the CPU.

\section{Method}
\label{sec:method}

\begin{figure*}[t]
    \centering
    \includegraphics[width=0.9\linewidth]{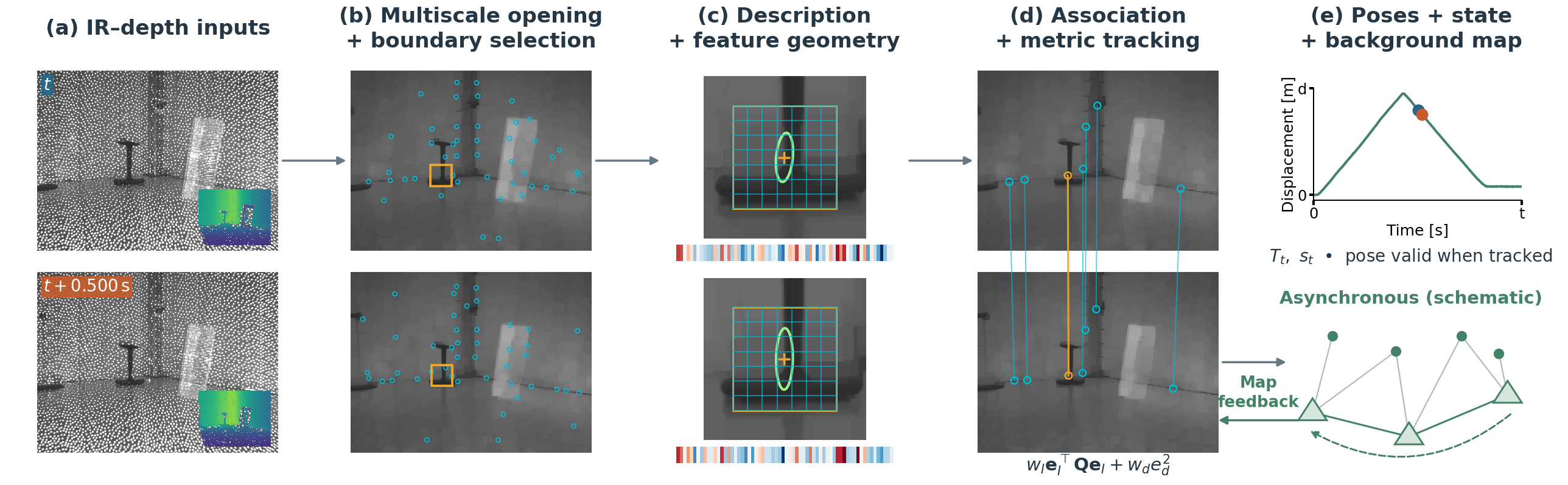}
    \vspace{-1.5em}
    \caption{AERIS SLAM pipeline}
    \label{fig:process}
\end{figure*}

The proposed work is summarised in Fig.~\ref{fig:process} and explained in detail in Algorithm \ref{alg:aeris}, where the front end removes compact projector patterns and then extracts boundary features from the scene. Each feature takes its depth from the registered depth image. The back end follows ORB-SLAM3 in RGB-D mode~\cite{campos2021orb}, with the observation model of Sec.~\ref{sec:likelihood} replacing the standard reprojection error. 

% \begin{figure}[h]
% \centering
% \begin{tikzpicture}[
%   font=\footnotesize,
%   box/.style={draw, rounded corners=2pt, align=center, minimum height=0.85cm, text width=2.35cm, inner sep=2pt},
%   src/.style={box, fill=gray!12},
%   fe/.style={box, fill=blue!8},
%   be/.style={box, fill=green!10},
%   arr/.style={-{Stealth[length=1.6mm]}, thick},
%   node distance=0.35cm and 0.45cm]
% \node[src] (ir) {Active IR image};
% \node[fe, below=of ir] (open) {Morphological opening\\(projector suppression)};
% \node[fe, below=of open] (det) {Boundary detection,\\64-D descriptor, sub-pixel};
% \node[src, right=of ir] (depth) {Registered depth};
% \node[fe, below=of depth] (lanes) {Depth at feature\\(valid $z>0$)};
% \node[be, below=0.95cm of lanes] (track) {Pose tracking:\\correlated $(u,u_r)$, directional $\mathbf Q$};
% \node[be, below=of track] (map) {Local BA ($\mathbf Q=\mathbf I$)\\and loop closure};
% \draw[arr] (ir) -- (open);
% \draw[arr] (open) -- (det);
% \draw[arr] (depth) -- (lanes);
% \draw[arr] (det.east) -- ++(0.15,0) |- (lanes.west);
% \draw[arr] (det.east) -- ++(0.15,0) |- (track.west);
% \draw[arr] (lanes) -- (track);
% \draw[arr] (track) -- (map);
% \end{tikzpicture}
% \caption{AERIS-SLAM overview.}
% \label{fig:pipeline}
% \end{figure}

\subsection{Projector suppression and boundary features}
\label{sec:features}

Projector dots are small, bright, and isolated, whereas the scene structures we seek to track, such as object edges, panel seams, and furniture outlines, extend over many pixels. Grey-scale morphological opening~\cite{soille2003morphological} suppresses these compact responses while retaining broader intensity variations, applied separately at every pyramid level since features are extracted at multiple levels and combined for tracking:
\begin{equation}
I_s = I_{\mathrm{raw}} \circ \mathcal{B},
\end{equation}
where $\mathcal{B}$ is a structuring element defined for the $640\times480$ input resolution and scaled with the pyramid resolution. All subsequent image processing uses $I_s$.

We compute horizontal and vertical Sobel derivatives of the opened image to locate intensity boundaries and estimate their orientation. The gradient magnitude $M=\sqrt{g_x^2+g_y^2}$ measures the strength of local intensity transitions, while the gradient direction defines the boundary normal and its perpendicular defines the tangent used for descriptor alignment. Using unnormalised Sobel derivatives of the 8-bit image, we discard responses with $M^2\leq1$, which is a fixed threshold excluding negligible responses whose boundary direction is undefined or poorly determined and retain local maxima along the gradient normal, so extended boundaries can contribute multiple features and the tangent is stored as an undirected axis in $[0^\circ,180^\circ)$.
\vspace{-1em}
\begin{algorithm}[!h]
\caption{AERIS-SLAM}
\label{alg:aeris}
\footnotesize
\begin{algorithmic}
\Require Associated IR--depth frames $(I_t,D_t)$;
         camera calibration; fixed feature settings;
         visual vocabulary $\mathcal{V}$
\Ensure Camera poses $T_t$, tracking states $s_t$,
        and map $\mathcal{M}$

\State Initialise an empty map $\mathcal{M}$

\For{each frame pair $(I_t,D_t)$}
    \State Construct the IR image pyramid
    \State Initialise feature set $\mathcal{F}_t \gets \varnothing$

    \For{each pyramid level $\ell$}
        \State Apply opening:
               $I_{s,\ell}\gets I_{\mathrm{raw},\ell}
               \circ\mathcal{B}_{\ell}$
        \State Compute Sobel gradients and their magnitudes
        \State Retain normal-direction maxima with $M^2>1$
        \State Rank by \eqref{eq:contrast}; select features
               using spacing and cell quotas
        \State Form tangent-aligned 192-D descriptions
        \State Project to 64 dimensions and normalise
        \State Compute $\mathbf{Q}$ using
               \eqref{eq:directional}
        \State Refine feature positions along their normals
        \State Convert positions to full-resolution coordinates
               and append to $\mathcal{F}_t$
    \EndFor

    \State Sample registered depth at each refined position
    \State For finite $z>0$, form $u_r=u-bf/z$;
           otherwise retain an image-only observation

    \If{$\mathcal{M}$ is not initialised}
        \State Attempt RGB-D initialisation using
               valid-depth features
    \Else
        \State Associate features with map landmarks
               using descriptor distances
        \State Estimate $T_t$ using
               \eqref{eq:likelihood}, directional
               $\mathbf{Q}$, and robust outlier rejection
        \State Attempt relocalisation if tracking fails
    \EndIf

    \State Record pose $T_t$ and tracking state $s_t$
    \If{tracking succeeds and a new keyframe is required}
        \State Queue the keyframe for background processing
    \EndIf
\EndFor

\Statex
\Statex \textbf{Asynchronous background tasks}
\State Update landmarks; run local BA with
       $\mathbf{Q}=\mathbf{I}$
\State Retrieve loop candidates using $\mathcal{V}$
\State Geometrically verify candidates and apply
       accepted loop corrections:
\end{algorithmic}
\end{algorithm}

Candidates are ranked by contrast relative to the surrounding intensity variation,
\begin{equation}
C = \frac{M}{8\max(\sigma_s,\,2)},
\label{eq:contrast}
\end{equation}
where $\sigma_s$ is the standard deviation of $I_s$ in a $17\times17$ window, floored at two grey levels to limit noise amplification in low-contrast areas, and the factor of eight is the $L_1$ norm of the Sobel kernel. Features are selected in decreasing order of $C$, subject to a minimum spacing and a per-cell quota that maintains spatial coverage.

\subsection{Description and place recognition}

Each feature is described using a tangent aligned $8\times8$ sampling grid with eight pixel spacing at the feature octave, sampling eight positions along each local axis from $-28$ to $28$ pixels and a fixed configuration that captures the spatial distribution of intensity and gradients around a boundary while bounding descriptor cost. At each of the 64 locations we sample the opened intensity and its derivatives along the tangent and normal, giving a standardised vector $\mathbf{z}\in\mathbb{R}^{192}$, which we compress to 64 dimensions with a fixed random projection~\cite{achlioptas2003database},
\begin{equation}
\mathbf{f} = \frac{\mathbf{P}\mathbf{z}}{\lVert\mathbf{P}\mathbf{z}\rVert_2},
\qquad P_{ij}\in\{\pm 1/\sqrt{192}\},
\end{equation}
where $\mathbf{P}\in\mathbb{R}^{64\times192}$ is generated once from a fixed seed. With 32-bit floating point storage, this cuts each descriptor from 768 to 256 bytes and lowers subsequent distance calculation cost and the resulting normalised 64-D descriptor is compared using Euclidean distance.

A feature's location is then refined along its quantised normal by fitting a parabola to the squared gradient magnitudes at three neighbouring samples $m_-$, $m_0$, $m_+$:
\begin{equation}
\delta = \operatorname{clip}_{[-0.5,\,0.5]}
\frac{m_- - m_+}{2(m_- - 2m_0 + m_+)},
\end{equation}
with $\delta=0$ when the fit is not concave.

For loop-candidate retrieval, we use DBoW2~\cite{galvez2012bags}, a hierarchical bag-of-words library, with a vocabulary built from our floating-point descriptors. It is trained once, offline, on 5000 active-IR frames (branching factor ten, five levels) collected with the same D455 camera in a separate indoor space, separate from the six Vicon recordings of Sec.~\ref{sec:setup}.

\subsection{Data association}
\label{sec:matching}
Map points projected into a new frame are matched by Euclidean distance between 64-D descriptors against candidates in a fixed-radius, octave-scaled search window, accepted only if they pass Lowe's ratio test~\cite{lowe2004distinctive} (threshold 0.8, as in Sec.~\ref{sec:failure}). A feature without valid depth can still be matched this way, or seed a landmark later by multi-view triangulation once sufficient parallax accumulates.
\vspace{-0.85em}

\subsection{Correlated IR--depth observations}
\label{sec:likelihood}

ORB-SLAM2/3 handle RGB-D input by converting depth $z$ into a synthetic right-image coordinate~\cite{mur2017orb2},
\begin{equation}
u_r = u - \frac{bf}{z},
\end{equation}
where $bf$ is the product of baseline and focal length.  The resulting observation is $(u,v,u_r)$, and the standard formulation treats the three residuals as independent. However, because $u_r$ is derived from the measured coordinate $u$, horizontal localisation error is shared by both coordinates. Treating these residuals as independent incorrectly weights this shared error, potentially distorting the balance between image and depth constraints during pose optimisation.

Let $(\hat{u},\hat{v},\hat{u}_r)$ denote the predicted projection of a landmark under the current camera pose, giving measurement-to-projection residuals, in pixels, of
\begin{equation}
e_u=u-\hat{u}, \qquad
e_v=v-\hat{v}, \qquad
e_{u_r}=u_r-\hat{u}_r.
\end{equation}
The image-position residual is $\mathbf{e}_I=(e_u,e_v)^\top$, and the disparity residual is
\begin{equation}
e_d=(u-u_r)-(\hat{u}-\hat{u}_r)=e_u-e_{u_r}.
\end{equation}

For example, a one-pixel horizontal localisation error with the correct depth produces $e_u=e_{u_r}=1$, yet the disparity residual $e_u-e_{u_r}=0$. Equal independent weights penalise this shared perturbation twice. We instead model image-position and disparity errors as independent quantities, so a common horizontal shift contributes to the image term without introducing a disparity penalty.

With image residual $\mathbf{e}_I=(e_u,e_v)^\top$, image precision $w_I=1/\sigma_\ell^2$ at the feature's octave $\ell$. The per-level pixel standard deviation $\sigma_\ell$ set by the 1.15 pyramid scale factor, as in ORB-SLAM3, and disparity precision $w_d=1/\sigma_d^2$, the observation cost is
\begin{equation}
L(\mathbf{e}) =
w_I\,\mathbf{e}_I^\top\mathbf{Q}\,\mathbf{e}_I
+ w_d\,(e_u-e_{u_r})^2,
\label{eq:likelihood}
\end{equation}
which corresponds to the information matrix
\begin{equation}
\mathbf{\Omega} =
\begin{bmatrix}
w_I Q_{11} + w_d & w_I Q_{12} & -w_d\\
w_I Q_{21} & w_I Q_{22} & 0\\
-w_d & 0 & w_d
\end{bmatrix}
\end{equation}
for the residual $(e_u,e_v,e_{u_r})$. Depth is read at full resolution, so $w_d$ does not include the pyramid scale factor carried by $w_I$. We use $\sigma_d=0.5$ disparity pixels throughout.

The image boundary provides a stronger localisation constraint across its normal than along its tangent. We represent this directional difference using the local structure tensor~\cite{bigun1987optimal}. At feature octave $\ell$, let $I_{s,\ell}$ denote the opened IR image and let:
\begin{equation}
\mathbf{g}_{\ell}(\mathbf{x}) =
\begin{bmatrix}
\partial_x I_{s,\ell}(\mathbf{x})\\
\partial_y I_{s,\ell}(\mathbf{x})
\end{bmatrix}
\end{equation}
be its spatial gradient, estimated using Sobel derivatives. Here, $\mathbf{x}=(x,y)^\top$ denotes a pixel location, and $\partial_x$ and $\partial_y$ denote derivatives along the horizontal and vertical image axes. For a feature detected at $\mathbf{p}$, we compute
\begin{equation}
\mathbf{J} =
\sum_{\mathbf{x}\in\mathcal{N}(\mathbf{p})}
\mathbf{g}_{\ell}(\mathbf{x})
\mathbf{g}_{\ell}(\mathbf{x})^\top,
\end{equation}
where $\mathcal{N}(\mathbf{p})$ is the pixel neighbourhood centred on $\mathbf{p}$ at that octave. The symmetric matrix $\mathbf{J}\in\mathbb{R}^{2\times2}$ summarises local gradient strength and orientation. Along a straight edge, its dominant eigenvector follows the edge normal, while the tangent has little gradient support.

We convert $\mathbf{J}$ into a dimensionless matrix $\mathbf{Q}$ that weights the image residual in \eqref{eq:likelihood}. For $\mathbf{J}\neq\mathbf{0}$, our regularised weighting rule is
\begin{equation}
\mathbf{Q} =
\frac{
\mathbf{J}+\alpha\operatorname{tr}(\mathbf{J})\mathbf{I}
}{
\lambda_{\max}(\mathbf{J})
+\alpha\operatorname{tr}(\mathbf{J})
},
\qquad \alpha=\frac{1}{16},
\label{eq:directional}
\end{equation}
where $\mathbf{I}$ is the $2\times2$ identity matrix, $\operatorname{tr}(\mathbf{J})=J_{11}+J_{22}$ is the trace, and $\lambda_{\max}(\mathbf{J})$ is the largest eigenvalue of $\mathbf{J}$. The dimensionless coefficient $\alpha$ controls the isotropic regularisation. We keep both $\alpha$ and the neighbourhood size fixed across all recordings. The denominator normalises the strongest directional weight to one. The isotropic term keeps the weakest weight at least $\alpha/(1+\alpha)=1/17$, preventing a singular weighting matrix. For an ideal straight edge, the normal and tangent weights are therefore $1$ and $1/17$, respectively. Thus, the chosen regularisation limits the directional information ratio to $17:1$. 

When $\mathbf{J}=\mathbf{0}$, the neighbourhood contains no gradient information from which to infer a preferred direction, and we explicitly set $\mathbf{Q}=\mathbf{I}$. Pose tracking uses \eqref{eq:likelihood} with directional $\mathbf{Q}$. Local bundle adjustment retains the same disparity term but sets $\mathbf{Q}=\mathbf{I}$, giving isotropic image weighting. Optimisation uses g2o~\cite{kummerle2011g2o}, following the ORB-SLAM3 framework. 

\begin{table*}[b]
  \centering
  \caption{IR--Depth Baselines}
  \label{tab:baselines}
  \footnotesize
  \setlength{\tabcolsep}{3pt}
  \begin{tabular}{@{}l ccccc ccccc@{}}
  \toprule
  & \multicolumn{5}{c}{Path length [m]}
  & \multicolumn{5}{c}{SE(3) ATE RMSE [m]}\\
  \cmidrule(lr){2-6}\cmidrule(l){7-11}
  Recording
  & Vicon & ORB & ORB opened & ICP & AERIS
  & Stationary & ORB & ORB opened & ICP & AERIS\\
  \midrule
  Dark FB
  & 9.60 & 0.20 & 3.31$^\dagger$ & 7.13 & 11.97
  & 1.519 & 1.518 & 1.743$^\dagger$\ (12.6\%) & 0.544 & \textbf{0.073}\\
  Dark SQ1
  & 13.20 & 0.29 & 0.76$^\dagger$ & 10.10 & 15.31
  & 2.137 & 2.136 & 0.595$^\dagger$\ (10.7\%) & 0.893 & \textbf{0.120}\\
  Dark SQ2
  & 26.38 & 0.32 & 3.42$^\dagger$ & 23.75 & 27.62
  & 2.176 & 2.176 & 1.831$^\dagger$\ (12.6\%) & 0.534 & \textbf{0.110}\\
  Dim FB
  & 7.92 & 0.18 & 15.99$^\dagger$ & 5.64 & 9.73
  & 1.290 & 1.290 & 0.804$^\dagger$ (89.4\%) & 0.647 & \textbf{0.033}\\
  Dim SQ1
  & 12.85 & 0.37 & 12.27$^\dagger$ & 10.76 & 14.25
  & 1.901 & 1.901 & 1.703$^\dagger$\ (40.2\%) & 0.778 & \textbf{0.091}\\
  Dim SQ2
  & 18.11 & 0.45 & 14.95$^\dagger$ & 14.05 & 19.62
  & 1.918 & 1.918 & 1.632$^\dagger$\ (36.3\%) & 1.408 & \textbf{0.090}\\
  \bottomrule
  \end{tabular}
  \parbox{\textwidth}{\footnotesize \centering
  $^\dagger$Tracking is lost; values cover the tracked portion only.}
  \end{table*}

\section{Experimental Setup}
\label{sec:setup}

\subsection{Recordings}
We use the RealSense D455 recordings from~\cite{shankar2026clearir}, captured in a Vicon equipped indoor arena. There are three trajectories, forward--backward motion (FB), one square lap (SQ1) and two laps (SQ2), each recorded in darkness and in dim light. The mean 8-bit intensity of the RGB stream is 4.8--4.9 in darkness and 22--54 in dim light, which is why the visible camera is of no use in the dark set. IR and depth are recorded at $640\times480$ and 30\,Hz. The dark recordings contain 988, 1258 and 881 IR frames and the dim recordings contain 862, 1631 and 1989 IR frames respectively.

\subsection{Implementation}
All runs use the same configuration of 3500 features, ten pyramid levels with a scale factor of 1.15, and the camera intrinsics from the manufacturer, no distortion, a 0.095\,m stereo baseline and a depth scale of 1000 units per metre. We run each recording ten times and report the mean and sample standard deviation over runs.

\subsection{Ground truth and metrics}
Vicon tracks a marker body rigidly attached to the camera and helps with establishing the ground truth as it localises based on observations made form multiple calibrated camera setups. We express every estimate at the body origin through the fixed camera-from-body transform $\mathbf{R}_{cb} = [\mathbf{e}_z, -\mathbf{e}_x, -\mathbf{e}_y]$, $\mathbf{t}_{cb} = (0.047, 0.319, -0.161)^\top$\,m, so that $\mathbf{p}_{wb} = \mathbf{p}_{wc} + \mathbf{R}_{wc}\mathbf{t}_{cb}$. Estimated poses are associated with vicon by timestamp and vicon positions are interpolated linearly and orientations by SLERP, within a 50\,ms tolerance and without fitting a time offset.

Absolute trajectory error (ATE) is the RMSE after a single rigid SE(3) alignment of the whole trajectory with scale fixed to one~\cite{umeyama1991least,sturm2012benchmark}. Relative pose error (RPE) is computed over 1\,s intervals, reporting translation and rotation separately~\cite{zhang2018tutorial}. Coverage is the fraction of IR frames with a tracked pose. As a diagnostic we also report ATE after Sim(3) alignment and the fitted scale.

\subsection{Baselines}
We compare against ORB-SLAM3 in RGB-D mode on the same raw IR and depth streams and calibration, the same system after opening of the IR image, and frame-to-frame depth-only ICP odometry~\cite{besl1992icp}. We also compare with the enhancement and reconstruction results reported in~\cite{shankar2026clearir} on the same recordings.

\section{Results}

\subsection{Correspondence consistency}
\label{sec:failure}

Table~\ref{tab:baselines} shows what happens when unmodified ORB-SLAM3 runs on the raw IR and depth streams. It initialises on every recording and never reports tracking loss. Over ten runs, it estimates only 0.18--0.45\,m of motion while the camera travels 7.9--26.4\,m, and its ATE matches that of a constant-position estimate to within 0.5\,mm. In other words, the system is tracking something that does not move with the scene.

\begin{figure}[h]
\centering
\includegraphics[width=0.9\columnwidth]{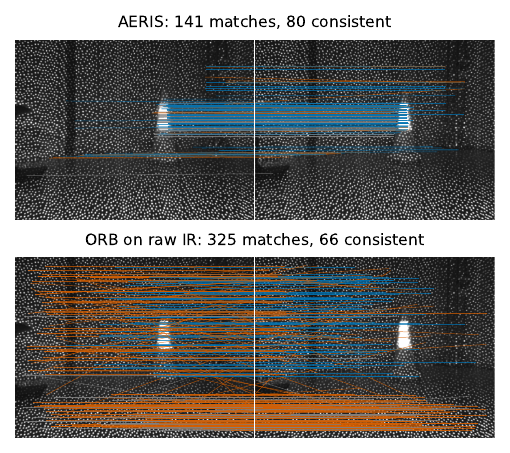}
\vspace{-1.3    em}
\caption{Frame-to-frame matches on dark FB}
\label{fig:matches}
\end{figure}

The feature matches confirm that this is the projector pattern as seen in Fig. \ref{fig:matches}. Between dark frames 100\,ms apart, the median pixel displacement of raw ORB matches is zero on all three trajectories, and 84\%, 79\% and 67\% of matches move by at most one pixel. Among matches with valid depth, 61\%, 68\% and 50\% are both nearly stationary in the image and inconsistent with the true motion by more than three pixels. These are the camera-fixed dots described in the introduction. Many matches are also observed on the ground or on walls as these are often featureless surfaces and having emitter dots on them projects it like a surface with features.

Removing the dots is not enough on its own as with opened images fed into ORB-SLAM3, the corner detector finds too few features to track reliably and tracking is lost on every recording, and the partial trajectories either cover a fraction of the true path or diverge, as on dim FB. Depth-only ICP odometry follows the motion but drifts, with ATEs between 0.53 and 1.41\,m.

To test the mechanism directly, we sample frame pairs about 100\,ms apart at one-second intervals through all six recordings. Each method keeps up to its 1000 highest-ranked features per frame, and matches are found with a mutual nearest-neighbour ratio test (threshold 0.8) without using pose or depth. For evaluation only, we back-project each source feature with its depth, move it with the relative Vicon motion and reproject it into the target frame. A match is consistent if the reprojection error lands within three pixels.

\begin{table}[b]
\vspace{-1em}
\centering
\caption{Correspondence Consistency}
\label{tab:corr}
\footnotesize
\setlength{\tabcolsep}{4pt}
\begin{tabular}{@{}ll ccc@{}}
\toprule
& Method & FB & SQ1 & SQ2\\
\midrule
\multirow{3}{*}{Dark} & Raw ORB    & 22.1\% (10471) & \phantom{0}9.7\%  (11149) & 14.9\%  (6250)\\
                      & Opened ORB & 64.1\%  (234)   & 70.0\%  (290)   & 68.5\%  (124)\\
                      & AERIS      & 69.8\%  (2801)  & 63.4\%  (2034)  & 50.6\%  (1090)\\
\midrule
\multirow{3}{*}{Dim}  & Raw ORB    & 31.1\%  (9518)  & 35.5\%  (15347) & 22.1\%  (17380)\\
                      & Opened ORB & 91.9\%  (657)   & 83.0\%  (1172)  & 81.7\%  (978)\\
                      & AERIS      & 81.9\%  (3533)  & 74.8\%  (4938)  & 69.4\%  (4756)\\
\bottomrule
\end{tabular}
\end{table}

\begin{figure*}[t]
\centering
\includegraphics[width=0.98\textwidth,height=0.27\textheight,keepaspectratio]{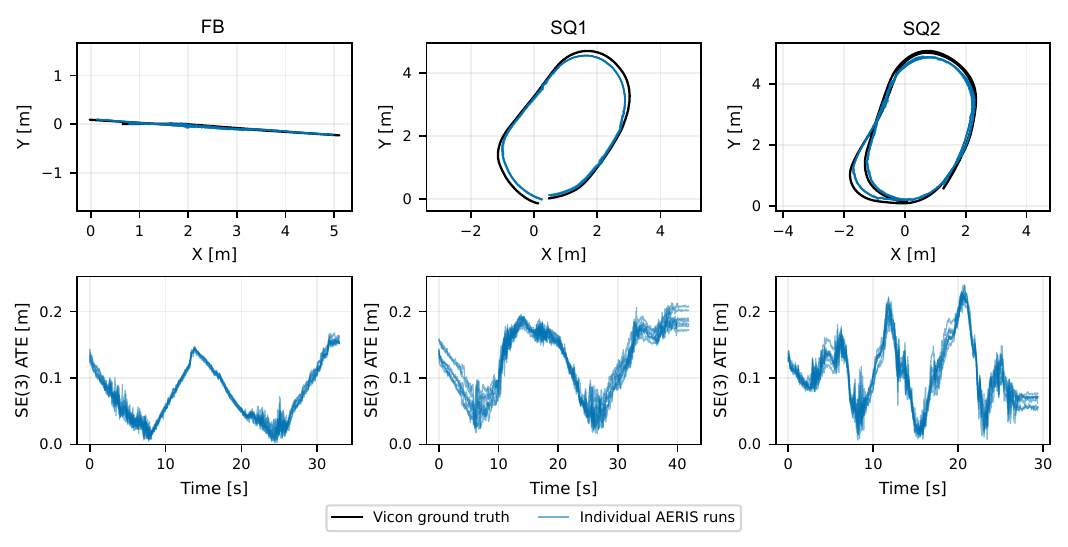}
\vspace{-1.5em}
\caption{Dark-sequence trajectories of all runs after rigid alignment to Vicon (top) and their translation error over time (bottom).}
\label{fig:trajectories}
\end{figure*}

Raw ORB produces many matches, but only 10--36\% of them agree with the true motion as seen in Table~\ref{tab:corr}. Opening raises ORB's consistent fraction above that of AERIS on five of the six recordings, so AERIS does not owe its advantage to purer matches. What it retains is structure. Opened ORB often finds far fewer than 1000 features, and supplies lower consistent matches per recording, whereas AERIS provides relatively as many under the same feature cap. The structural front end therefore keeps enough correct correspondences for motion estimation without the outlier fraction of raw ORB.

\subsection{Trajectory accuracy}\vspace{-0.2em}
AERIS-SLAM tracked every frame in all 60 runs. Table~\ref{tab:accuracy} lists the errors and Fig.~\ref{fig:trajectories} shows the dark trajectories. Rigid ATE is 3.3, 9.1 and 9.0\,cm in dim light and 7.3, 12.0 and 11.0\,cm in darkness, with run-to-run standard deviations of at most 0.5\,cm, demonstrsting the high repeatability of the proposed approach. The dark recordings are harder, plausibly because the opened IR image retains less contrast without ambient light while dark SQ2 is also the fastest trajectory, covering two laps in under 30\,s, and has the largest one-second RPE.

Allowing a similarity transform reduces ATE to 0.015--0.068\,m, with fitted scales of around 1.04. Part of the remaining error is therefore a small, consistent scale difference between our estimate and Vicon, which we return to in Sec.~\ref{sec:discussion}.

\begin{table}[b]
\centering
\caption{AERIS-SLAM Trajectory Accuracy}
\label{tab:accuracy}
\footnotesize
\setlength{\tabcolsep}{3pt}
\begin{tabular}{@{}l c c cc cc@{}}
\toprule
& & ATE [m] & \multicolumn{2}{c}{Sim(3) diagnostic} & \multicolumn{2}{c}{RPE (1\,s)}\\
\cmidrule(lr){4-5}\cmidrule(l){6-7}
Recording & $T$ [s] & SE(3) & ATE [m] & Scale & [mm] & [$^\circ$]\\
\midrule
Dim FB   & 28.7 & $0.033\pm0.003$ & 0.015 & 1.044 & 18.2 & 0.44\\
Dim SQ1  & 54.4 & $0.091\pm0.005$ & 0.045 & 1.043 & 20.1 & 0.60\\
Dim SQ2  & 64.4 & $0.090\pm0.002$ & 0.041 & 1.044 & 20.5 & 0.59\\
Dark FB  & 32.9 & $0.073\pm0.001$ & 0.028 & 1.046 & 27.6 & 0.51\\
Dark SQ1 & 41.9 & $0.120\pm0.004$ & 0.068 & 1.048 & 24.0 & 0.72\\
Dark SQ2 & 29.4 & $0.110\pm0.005$ & 0.067 & 1.042 & 62.6 & 1.73\\
\bottomrule
\end{tabular}\\[2pt]
\parbox{\columnwidth}{\footnotesize Means over ten runs; Coverage is 100\% in every run.}
\end{table}

\begin{table*}[!t]
\centering
\caption{Comparison With Enhancement and Reconstruction Pipelines (ATE [m])}
\label{tab:published}
\footnotesize
\setlength{\tabcolsep}{5pt}
\begin{tabular}{@{}l l cccccc@{}}
\toprule
& & \multicolumn{3}{c}{Dim light} & \multicolumn{3}{c}{Darkness}\\
\cmidrule(lr){3-5}\cmidrule(l){6-8}
Method & Input & FB & SQ1 & SQ2 & FB & SQ1 & SQ2\\
\midrule
Retinex~\cite{cai2017retinex}       & RGB-D & $0.064\pm0.02$ & $0.163\pm0.05$ & $0.168\pm0.05$ & DNI & DNI & DNI\\
CLAHE~\cite{zuiderveld1994clahe}    & RGB-D & $0.069\pm0.03$ & $0.156\pm0.05$ & $0.169\pm0.05$ & DNI & DNI & DNI\\
Zero-DCE~\cite{guo2020zerodce}      & RGB-D & $0.065\pm0.02$ & $0.147\pm0.05$ & $0.190\pm0.05$ & DNI & DNI & DNI\\
LLFormer~\cite{wang2023llformer}    & RGB-D & $0.067\pm0.03$ & $0.156\pm0.05$ & $0.183\pm0.05$ & DNI & DNI & DNI\\
CIDNet~\cite{yan2025hvi}            & RGB-D & $0.069\pm0.03$ & $0.560\pm0.22$ & $0.178\pm0.05$ & DNI & DNI & DNI\\
Raw IR~\cite{detone2018superpoint}  & IR-D  & DNI & DNI & DNI & DNI & DNI & DNI\\
U-Net~\cite{ronneberger2015unet}    & IR-D  & $0.072\pm0.03$ & $0.161\pm0.06$ & $0.164\pm0.06$ & $0.097\pm0.05$ & $0.167\pm0.05$ & $0.168\pm0.06$\\
CLEAR-IR~\cite{shankar2026clearir}  & IR-D  & $0.070\pm0.03$ & $0.164\pm0.06$ & $0.137\pm0.07$ & $0.092\pm0.04$ & $0.159\pm0.05$ & $0.159\pm0.12$\\
\midrule
AERIS-SLAM (ours) & IR-D & $\mathbf{0.033\pm0.003}$ & $\mathbf{0.091\pm0.005}$ & $\mathbf{0.090\pm0.002}$ & $\mathbf{0.073\pm0.001}$ & $\mathbf{0.120\pm0.004}$ & $\mathbf{0.110\pm0.005}$\\
\bottomrule
\end{tabular}\\[2pt]
\parbox{\textwidth}{\footnotesize \hspace{0.5cm} DNI: did not initialise.}
\end{table*}

The infrared image reconstruction work in~\cite{shankar2026clearir} evaluated low-light enhancement and IR reconstruction on the same six recordings, each feeding SuperPoint features~\cite{detone2018superpoint} to ORB-SLAM3. Table~\ref{tab:published} places AERIS-SLAM alongside those results. In darkness, none of the RGB enhancement methods initialised, since there is almost no signal to enhance, and SuperPoint on raw IR failed for the same reason as ORB as a result of the projector pattern. Only the IR reconstruction networks produced trajectories. AERIS-SLAM's mean ATE is 21--31\% below CLEAR-IR in darkness and 34--52\% below it in dim light, without a learned front end or a GPU.

\subsection{Component analysis}
\label{sec:components}

\begin{table*}[t]
\centering
\caption{Cumulative Build-Up of AERIS-SLAM (SE(3) ATE [m], Mean $\pm$ SD Over Ten Runs)}
\label{tab:ablation}
\footnotesize
\setlength{\tabcolsep}{2.5pt}
\begin{tabular}{@{}l cccccc@{}}
\toprule
& \multicolumn{3}{c}{Dim light} & \multicolumn{3}{c}{Darkness}\\
\cmidrule(lr){2-4}\cmidrule(l){5-7}
Configuration & FB & SQ1 & SQ2 & FB & SQ1 & SQ2\\
\midrule
Structural, raw IR
& $1.283\pm0.000$
& $1.901\pm0.000$
& $1.918\pm0.000$
& $1.513\pm0.001$
& $2.136\pm0.000$
& $2.164\pm0.005$\\

+ Opening
& $1.750\pm0.040$
& $1.729\pm0.032$
& $1.831\pm0.066$
& $1.634\pm0.129$
& $1.982\pm0.025$
& $2.073\pm0.197$\\

+ Correlated $u,u_r$
& $0.036\pm0.005$
& $0.558\pm0.486$
& $0.517\pm0.740$
& $0.073\pm0.007$
& $0.133\pm0.009$
& $0.206\pm0.003$\\

+ Loop closure
& $0.036\pm0.004$
& $0.350\pm0.196$
& $0.133\pm0.007$
& $0.073\pm0.007$
& $0.138\pm0.012$
& $0.197\pm0.012$\\

+ Directional $\mathbf{Q}$ (full)
& $\mathbf{0.033\pm0.003}$
& $\mathbf{0.091\pm0.005}$
& $\mathbf{0.090\pm0.002}$
& $\mathbf{0.073\pm0.001}$
& $\mathbf{0.120\pm0.004}$
& $\mathbf{0.110\pm0.005}$\\
\bottomrule
\end{tabular}
\end{table*}
Table~\ref{tab:ablation} builds the system up one component at a time. The starting point runs our structural detector and descriptor on the raw IR image, with independent image and synthetic-right-coordinate residuals, isotropic image weights and no loop closure. The descriptor, feature budget, camera parameters and depth noise stay fixed throughout.

Without opening, the structural detector locks onto the projector pattern and its errors closely match the stationary estimates in Table~\ref{tab:baselines}. Opening removes that failure but, with the standard independent residuals, tracking becomes unstable and coverage varies across sequences. Adding the correlated residual of \eqref{eq:likelihood} helps to reduce the ATE significantly across all sequrnce. Loop closure improves the sequences that have a revisit of a observed viewpoint, most clearly it's effect is observed in dim SQ2 which reduces from 0.517 to 0.133\,m, but dim SQ1 still varies widely between runs. Directional weighting then removes most of that spread, reducing dim SQ1 ATE from 0.350 to 0.091\,m and dark SQ2 from 0.197 to 0.110\,m, and gives full coverage in all 60 runs. The final row uses exactly the runs in Table~\ref{tab:accuracy}.

We also tested other refinements on top of this system like pooling depth along the boundary tangent, adding depth from lanes on either side of the boundary, and extra match checks based on depth agreement and a rotation histogram. Each kept full coverage, but none changed ATE consistently as relative to the system above, the mean changes ranged from $-4.7$ to $+8.4$\,mm across recordings.

\subsection{Processing time}
We process recorded streams offline on an Intel Xeon w9-3475X with eight threads. Over all six recordings, the median times for feature extraction, matching and the tracking front end are 13.8, 11.3 and 42.3\,ms per frame (95th percentiles 15.3, 16.7 and 53.0\,ms), excluding the first 30 frames of each recording. End-to-end throughput, with mapping and loop closure running on their own threads, is 19.3 frames/s (17.5--20.2 across recordings), below the 30\,Hz camera rate.

\section{Discussion}
\label{sec:discussion}

The experiments point to one dominant effect. On raw active IR, a conventional feature tracker is drawn to the projector pattern, and because that pattern does not move with the scene, the tracker reports near-zero motion while appearing healthy. Removing the pattern is necessary but not sufficient. A corner detector has little left to respond to after opening, whereas boundaries survive it and even boundary features only produce a working tracker once their image and depth measurements are weighted as in Sec.~\ref{sec:likelihood}. The cumulative build-up makes this explicit as opening without the correlated residual fails, and the depth refinements matter far less than the observation model.

Emitter interleaving is an alternative worth comparing. Alternating emitter on and emitter off frames gives the tracker a pattern free image~\cite{nvidia2026interleaving}, but in darkness the emitter off image is lit only by whatever ambient near-IR is present. Our recordings were made with the emitter on throughout, so we could not test interleaving here as the properties will depend on the environment.

The fitted Sim(3) scales indicate that our trajectories are 1.5-2.5\% shorter than the Vicon reference. The likely sources are a bias in the camera's depth scale, an error in the camera-to-body transform, or a bias in the estimator itself, and this is more evident in Table \ref{tab:published} as the scale for ATE is around 1.04 across all the trajectories. 

All six recordings come from one indoor scenes, so the results establish accuracy and repeatability in an indoor low light and extreme low light setting but will exhibit difficulty in outdoor scenes such as a flight in the open world as this research is reliant on the emitter dots and the projected emitter laser will never reach back to the detector. Opening also removes genuine texture smaller than the structuring element, and depth read at a boundary pixel can fall on either side of an occlusion. To fix this we also tested local depth sampling to reduce missing measurements, however, it did not consistently improve accuracy in the trajectory recordings (Sec.~\ref{sec:components}), so the system rather retains depth sampled form single pixels.

\vspace{-0.5em}
\section{Conclusion} 
We present AERIS-SLAM, a sparse metric SLAM system that uses emitter-on IR and registered depth without learnt image reconstruction. The morphological opening suppresses compact projector responses, allowing the front end to track the remaining boundaries of the scene. The estimator accounts for shared image-coordinate error and the directional uncertainty of these boundary observations. Across six Vicon-referenced indoor recordings in darkness and dim light, AERIS-SLAM maintains continuous tracking and recovers scene motion, whereas ORB-SLAM3 reports successful tracking but estimates nearly stationary trajectories failing to differentiate true motion from the emitter dots. These results demonstrate that emitter-on IR can provide useful visual constraints for metric SLAM when the front end distinguishes scene structure from projected texture.

\section*{Acknowledgment}
RAICo contributed to this work by providing funding and a supportive research environment.
\bibliographystyle{IEEEtran}
\bibliography{references}

\end{document}